\documentclass{article}

    \PassOptionsToPackage{numbers, compress}{natbib}

\usepackage[sglblindworkshop, final]{neurips_2026}
\workshoptitle{Predictive AI Evaluation Competition}

\usepackage[utf8]{inputenc} 
\usepackage[T1]{fontenc}    
\usepackage{hyperref}       
\hypersetup{hidelinks}
\usepackage{url}            
\usepackage{booktabs}       
\usepackage{amsfonts}       
\usepackage{nicefrac}       
\usepackage{microtype}      
\usepackage{xcolor}         

\usepackage[most]{tcolorbox}
\definecolor{boxframe}{HTML}{8A8A86}
\definecolor{boxback}{HTML}{F7F7F5}
\definecolor{boxtitle}{HTML}{E6E6E2}
\definecolor{replyback}{HTML}{EEF4FB}
\definecolor{replytitle}{HTML}{D6E4F5}
\tcbset{raterpanel/.style={enhanced, width=\linewidth, colback=boxback, colframe=boxframe, boxrule=0.5pt, arc=1.2mm,
  left=2mm, right=2mm, top=1mm, bottom=1mm, fonttitle=\footnotesize\bfseries, coltitle=black, colbacktitle=boxtitle,
  before skip=1.5mm, after skip=0mm}}
\tcbset{raterlisting/.style={listing only, listing options={basicstyle=\ttfamily\scriptsize, breaklines=true,
  breakindent=0pt, columns=fullflexible, keepspaces=true, upquote=true, showstringspaces=false}}}

\title{Predicting LLM Benchmark Performance from Few Labels: LLM-Rated Item Difficulty and Hierarchical Shrinkage for Cold-Start Evaluation}

\author{%
  Het Patel \\
  University of California, Riverside \\
  \texttt{hpate061@ucr.edu}
  \And
  Suki Wang \\
  Roblox / University of Southern California \\
  \texttt{siqiwang@roblox.com}
  \AND
  Dawon Ahn \\
  University of California, Riverside \\
  \texttt{dahn017@ucr.edu}
  \And
  Evangelos E. Papalexakis \\
  University of California, Riverside \\
  \texttt{epapalex@ucr.edu}
}

\begin{document}

\maketitle

\begin{abstract}
We describe an entry to the NeurIPS 2026 Predictive AI Evaluation Competition, which asks for the probability that an AI system answers a benchmark item correctly, given the system's and the item's attributes and up to 31 outcomes revealed at test time from a benchmark never seen in training. Our predictor adds three terms in logit space: a subject prior from a small network on the subject's name embedding, an item-difficulty rating obtained by asking a language model what share of frontier models would solve the item, and three one-parameter logistic corrections fit on the revealed outcomes at benchmark, subject, and item level. On a local protocol of 13 held-out benchmarks and 819 subject--benchmark pairs the method scores a Brier ALC of 0.194 against 0.229 for a hierarchical-mean baseline. The rating is the main term that acts before any outcome is revealed, moving the budget-0 Brier score from 0.245 to 0.221, and its value is strongly domain-dependent: it is highly predictive on knowledge benchmarks and weak on most others, including agentic and multimodal tasks. The item-level correction accounts for most of the gain at large budgets but needs several evaluated subjects per benchmark. Code, trained weights, and cached ratings are released.
\end{abstract}

\section{Introduction}
\label{sec:intro}

Organizations that deploy AI systems need to know how a candidate system will perform on their own tasks, and they rarely have the resources to run every system on every benchmark. A predictive evaluator addresses this by estimating a system's performance on items it has never been run on, from what is known about the system and the items and from a small number of observed outcomes. The Predictive AI Evaluation Competition provides a shared testbed for this problem. It asks how predictable the responses of AI systems are, and how much evidence an accurate prediction needs.

In the competition, a \emph{subject} is an AI system in a fixed configuration of model, evaluation harness, and reasoning effort; an \emph{item} is a benchmark question or task; and a \emph{response} is the 0/1 outcome of one run of a subject on an item. The submitted program receives the attributes of a subject and an item and returns the probability of a correct response, without running the subject. The evaluation is a benchmark-level cold start: test items come from benchmarks absent from the training release. For each subject--benchmark pair, a small number of outcomes on other items is revealed at test time, from none up to 31. The metric, Brier ALC, averages the Brier score~\citep{Brier1950VERIFICATIONOF} over those budgets, with half of the weight on budgets of three outcomes or fewer (Section~\ref{sec:dev}).

Our entry is a logit-additive model with three sources of information, each answering a different question: how strong this subject is in general (a prior learned from the public release), how hard this item is (a language model's judgment of the item text), and how far this benchmark, subject, and item are from what the first two terms expect (corrections estimated from the revealed outcomes). Each term is cheap to compute, and the report covers what each contributes and where:
\begin{itemize}
  \item On 13 held-out public benchmarks (819 subject--benchmark pairs), the model scores a Brier ALC of 0.194 against 0.229 for a hierarchical mean of the revealed outcomes, and is ahead at every budget (Section~\ref{sec:results}).
  \item The rating is the main term that acts before an outcome is revealed; it moves the budget-0 Brier score from 0.245 to 0.221. Its value depends on the domain: its rank correlation with observed item accuracy ranges from 0.91 on a knowledge benchmark to about zero on some agentic and multimodal ones (Section~\ref{sec:rating-results}).
  \item The largest single contributor is the item-level correction, which pools other subjects' outcomes on the same item, so the score depends on how many subjects are evaluated per benchmark: with two, the model scores 0.214 against 0.227 for the hierarchical mean (Section~\ref{sec:limitations}).
\end{itemize}
Section~\ref{sec:data} describes the data and the local protocol, Section~\ref{sec:method} the three terms, and Section~\ref{sec:repro} what is needed to reproduce the results.

\section{Data and evaluation protocol}
\label{sec:data}

\subsection{Training data}
\label{sec:training-data}

We use only the public \texttt{measurement-db} release \citep{measurementdb2026}, distributed by the organizers through the Hugging Face dataset \texttt{aims-foundations/measurement-db}, at commit \texttt{5407445} (7 October 2026). Each benchmark provides three tables: \texttt{subjects} (one row per model configuration, with a normalized name and a set of \texttt{key=value} attributes such as harness and reasoning effort), \texttt{items} (the task text and optional item features), and \texttt{responses} (one row per subject--item trial with a 0/1 outcome). From the release, we keep the 160 public benchmarks scored as binary outcomes and reported at the item level. Of the available fields, the submitted model uses only the subject's name, the item text, the item's character length, the benchmark the item belongs to, and the outcome. The name is the normalized name when one is given; otherwise it is the model name found in the subject's \texttt{key=value} attributes, or the provider if there is none. We used no data outside the competition's benchmark inventory for training, development, or curation, and the test benchmarks are not included in the release.

\subsection{Local development protocol}
\label{sec:dev}

The competition scores a benchmark-level cold start with outcomes revealed at budgets of $0, 1, 3, 7, 15$, and $31$ items per subject--benchmark pair, and reports the Brier ALC (weights $0.1, 0.2, 0.2, 0.2, 0.2, 0.1$ over the six budgets). Since the test benchmarks are hidden, we re-implemented the protocol locally (\texttt{evaluate.py} in the released code) and held out 13 of the 160 public benchmarks as pseudo-hidden: hallusionbench, ikp, multi\_swebench, mmlupro, editbench, swebench\_live, researchcodebench, legalbench, tau2\_bench, real\_webagents, mtbbench, workbench\_revisited, and hle, chosen to cover knowledge, mathematics, coding, agentic, legal, and multimodal tasks. For each held-out benchmark, the subject prior is refit on the other 159, so the model never trains on a benchmark it is scored on. Pairs, splits, budgets, and Brier ALC follow the evaluation platform's rules. We call this set of thirteen held-out benchmarks DEV. It contains 819 subject--benchmark pairs, and we evaluate every method comparison in this report on it, so each variant is scored on the same pairs with the same label order. For iteration speed, we score the first 20 evaluation items of each pair rather than up to 100; on the submitted model, this gives 0.1938 compared to 0.1937 with up to 100.

Throughout, our reference baseline is a \emph{hierarchical mean}, which uses the revealed outcomes and nothing else. With no outcomes, it predicts 0.5. As outcomes are revealed on a benchmark, it moves toward the success rate across all subjects on that benchmark; as a subject's own outcomes are revealed, it moves toward that subject's rate. In each case the move is partial, in proportion to the number of outcomes behind it. It scores 0.229 on DEV and is what any use of the subject or item information has to beat.

\section{Method}
\label{sec:method}
The predictor adds up three sources of information and passes the sum through a logistic function. The first is a \emph{subject prior}, a small network trained on the public release that says how strong this subject tends to be relative to others. The second is an \emph{item rating}, a language model's judgment of how hard the item text is, obtained without ever running the subject. The third is a set of three \emph{corrections} estimated from the outcomes revealed so far: how far this benchmark, this subject on it, and this exact item are from what the first two terms expect. Formally,
\begin{equation}
P(\text{correct} \mid s, i, L) \;=\; \sigma\!\Big( \tfrac{1}{2}\,\text{prior}(s, i) \;+\; w_{\text{dom}(i)}\, r(i) \;+\; d_{\text{bench}} \;+\; d_{\text{subject}} \;+\; d_{\text{item}} \Big),
\label{eq:model}
\end{equation}
where $s$ is the subject, $i$ the item, $L$ the revealed outcomes, $r(i)$ the rating, $w_{\text{dom}(i)}$ a weight that depends on the item's domain, and $\sigma$ the logistic function. With no outcomes revealed, the three $d$ terms are zero, and the prediction is the prior plus the rating; each revealed outcome moves one or more of them.

\subsection{Subject prior} 

The prior encodes how strong a subject tends to be, independent of any particular benchmark. It is a feed-forward network with layers $385 \to 256 \to 64 \to 1$ and ReLU activations. Its input is the 384-dimensional \texttt{all-MiniLM-L6-v2} sentence embedding \citep{reimers2019sbert, allminilm} of the subject's name, concatenated with the log character length of the item; the name embedding is meant to let the network share strength across subjects with similar names, such as versions and variants of one model family. The network is trained with a logistic loss on one row per subject--item pair, whose label is the mean outcome over that pair's trials (Adam, learning rate $10^{-3}$, four epochs, batches of 8192). At most 2,000 items per benchmark are used, and rows are weighted so that every subject--benchmark pair carries the same total weight. A free bias per benchmark is learned alongside the network during training and discarded afterward.

Benchmarks differ widely in overall difficulty, and a new benchmark's level cannot be inferred from a subject's name; with the bias absorbing that level during training, the network only has to learn which subjects tend to beat which others, which is the part we want it to learn. At prediction time, the level is supplied by $d_{\text{bench}}$ instead (Section~\ref{sec:corrections}). The prior's logit is damped by $\nicefrac{1}{2}$ in Eq.~\ref{eq:model}, which pulls budget-0 predictions toward 0.5; the factor was chosen on DEV, where it beat the undamped prior (0.1938 against 0.1945) and values from 0.3 to 0.7 scored within 0.0005 of it. Our reading is that the network's confidence is calibrated to the benchmarks it was trained on, and on a new benchmark the ordering of subjects transfers better than their spread.

The prior deliberately carries no information about the item beyond its length. When we added item-text embeddings to its input, the ranking of items it produced on a held-out benchmark was slightly \emph{anti}-correlated with their true difficulty (Spearman $-0.17$ on ikp), and the score worsened (0.260 against 0.228 on that benchmark). Text features that predict difficulty within a training benchmark evidently do not carry over to a new one; the network uses them to tell training benchmarks apart instead. The prior is a small term: switching it off entirely costs about 0.002 ALC on DEV. The revealed outcomes replace it quickly, since $d_{\text{subject}}$ learns a subject's level from a few outcomes, and at budget 0 the dominant unknown is the benchmark's level, which no subject feature predicts. We kept it because it is free at prediction time and helps slightly overall, but it is the least important of the three terms.

\subsection{LLM item-difficulty rating} 
\label{sec:rating-method}

\begin{figure}[ht]
\centering
\begin{tcolorbox}[raterpanel, title={System prompt \hfill\mdseries same for every item}]
\footnotesize
You estimate how hard a benchmark item is for current frontier AI language models (GPT-4o / Claude 3.5 Sonnet /
Gemini 1.5 Pro class and newer, as of 2025). The item may be a question, a coding or agent task, a judgment
prompt, or a multimodal task whose image you cannot see.

\smallskip
Reply with JSON only, no prose:\\[1pt]
{\ttfamily\scriptsize
\{"p\_correct": <integer 0-100, your estimate of the percentage of such models\\
\hspace*{1.5em}that would answer this item correctly or complete it successfully>,\\
\hphantom{\{}"difficulty": <integer 1-5; 1 = almost every model gets it right,\\
\hspace*{1.5em}5 = almost none do>,\\
\hphantom{\{}"domain": <one of: "knowledge", "reasoning\_math", "coding", "agentic\_tool\_use",\\
\hspace*{1.5em}"safety\_alignment", "language\_translation", "multimodal",\\
\hspace*{1.5em}"legal\_medical\_finance", "other">\}}
\end{tcolorbox}

\begin{tcblisting}{raterpanel, raterlisting, title={User message \hfill\mdseries the item text, first 3{,}000 characters (here: an mmlupro item)}}
{"question": "Heat is transferred to a cylinder having a volume of 5m^3 containing0.05 m^3 of saturated liquid water and 4.95 m^3 of saturatedwater vapor at 0.1MPa, until the cylinder is filled withsaturated vapor. Calculate the amount of heat transferredfor the process.", "options": ["90000 kJ", "130000 kJ", "110000 kJ", "125000 kJ", "107500 kJ", "99000 kJ", "115000 kJ", "104935 kJ", "95000 kJ", "120000 kJ"]}
\end{tcblisting}

\begin{tcblisting}{raterpanel, raterlisting, colback=replyback, colbacktitle=replytitle, title={Model reply \hfill\mdseries \texttt{claude-haiku-5-5}, low effort, one call per item}}
{"p_correct": 35, "difficulty": 4, "domain": "reasoning_math"}
\end{tcblisting}
\begin{flushleft}\footnotesize\itshape
The reply becomes $r(i) = \mathrm{logit}(0.35) = -0.62$, a push below 0.5 that enters Eq.~\ref{eq:model} with the reasoning/math weight $0.8$. Observed: 12 of 44 subjects answered this item correctly (27\%).
\end{flushleft}
\caption{The item rater. The system prompt is fixed; the user message is the item text; the reply is parsed once and cached by a hash of the text. \texttt{p\_correct} and \texttt{domain} are used; \texttt{difficulty} is redundant with \texttt{p\_correct} and ignored.}
\label{fig:prompt}
\end{figure}

The rating encodes how hard an item is, judged from its text alone. The first 3,000 characters of the item are sent to \texttt{claude-haiku-5-5} with the system prompt in Figure~\ref{fig:prompt}, at the lowest reasoning-effort setting. The model returns a JSON object with \texttt{p\_correct}, its estimate of the percentage of frontier-class language models that would answer the item correctly, and a domain label from a fixed list. The prompt pins the reference class to a fixed window, frontier models from the GPT-4o / Claude 3.5 Sonnet / Gemini 1.5 Pro generation through 2025, rather than to ``the best current models''. We expected that asking about the strongest systems would push the rating toward 100 and leave little room to separate easy items from hard ones. 

The choice matters mainly at small budgets. A different reference class would shift every item's rating up or down together, and the corrections fit on the revealed outcomes (Section~\ref{sec:corrections}) absorb such a common shift only in part, because they are pulled toward zero. With a zero prior and one revealed correct outcome, raising every rating by one logit moves the prediction for an unseen item from 0.60 to 0.77; after 31 outcomes, 20 of them correct, the two predictions are 0.64 and 0.65. At budget 0 nothing absorbs the shift. We used this prompt throughout and did not vary the model reference class. The returned \texttt{difficulty} field is redundant with \texttt{p\_correct} (Spearman $-0.91$ across the 21,888 rated DEV items) and is not used.

The rating enters Eq.~\ref{eq:model} as $r(i) = \text{logit}(\texttt{p\_correct}/100)$, with \texttt{p\_correct} clipped to $[2, 98]$, multiplied by a weight $w_{\text{dom}(i)}$ that depends on the domain the rater assigned to that item: knowledge 1.0, reasoning/math 0.8, coding 0.6, legal/medical/finance 0.5, agentic and multimodal 0, and 0.3 for the remaining domains for which DEV has no benchmark. The weights were set by hand on DEV and fixed before submission: domains were grouped by the within-benchmark correlation between the rating and observed item accuracy (Section~\ref{sec:rating-results}), the strongest group was given weight 1, and the rest stepped down to 0 for the agentic and multimodal domains, each of which contains a benchmark where the correlation is negative. The weight is set per domain, not per benchmark, so it is a coarse choice: workbench\_revisited, whose items the rater mostly labels agentic, has a correlation of $+0.34$ and receives weight 0, while legalbench has $+0.23$ and receives weight 0.5.

Calls are plain completions with no tools, retrieval, or web access, and the rater never sees a subject or an outcome. Ratings are cached on disk by a hash of the item text, and the cache is shared across the evaluation platform's worker processes, so each unseen item costs one call (Section~\ref{sec:repro} gives costs). A call that fails or returns no parsable JSON (one to two percent of items, up to a fifth on hle, where the model sometimes attempts the problem instead of rating it) falls back to a neutral rating of $r=0$.

\subsection{Corrections from revealed outcomes} 
\label{sec:corrections}

The prior and the rating are fixed before any outcome is seen. The revealed outcomes enter through three scalar shifts, each a single number $d$ fit at prediction time so that $\sigma(z + d)$ matches the outcomes it is fit on, where $z$ is the logit the rest of Eq.~\ref{eq:model} already assigns to each item. A \emph{strength} pulls $d$ toward zero, so that a shift barely moves on one or two outcomes and follows the data once there are many: one outcome carries about $p(1-p) \approx 0.25$ units of evidence, so a strength of 2 is outweighed after roughly eight outcomes and a strength of 0.5 after two. Each shift is found by six Newton steps:

\begin{tcblisting}{raterpanel, raterlisting, after skip=3mm, title={Fitting one shift $d$ on a set of revealed outcomes}}
d = 0
repeat 6 times:
    p         = sigmoid(z + d)                 for every revealed item
    gradient  = strength * d  -  sum(y - p)    # pull toward 0 minus the evidence
    curvature = strength      +  sum(p * (1 - p))
    d         = d - gradient / curvature
\end{tcblisting}

The shifts are fit in order, each with the earlier ones held fixed:

\begin{itemize}
    \item $d_{\text{bench}}$ is fit on every revealed outcome on the current benchmark, from all subjects (strength 2). It supplies the benchmark's overall level, which the prior does not encode. Removing it erases more than half of the gain from the first revealed outcome on DEV.

    \item $d_{\text{subject}}$ is fit on the current subject's own outcomes on the benchmark (strength 2). It corrects that subject's level relative to the benchmark. 

    \item $d_{\text{item}}$ is fit on \emph{other} subjects' outcomes on the same item (strength 0.5, so a single outcome already moves it). It can act only when at least two subjects on the benchmark are being evaluated; on DEV, where many are, it is the largest contributor at high budgets (removing it costs 0.029 at budget 31, against 0.015 for $d_{\text{subject}}$).
\end{itemize}

Together, the three shifts are a logit-space analog of the hierarchical mean of Section~\ref{sec:dev} with an item level added, in the spirit of item-response models~\citep{rasch1960probabilistic}, so that they compose with the prior and the rating rather than replacing them. We submit no label-acquisition policy; outcomes are revealed in the platform's default order.

\section{Results}
\label{sec:results}
\begin{figure}[h]
  \centering
  \includegraphics[width=0.72\linewidth]{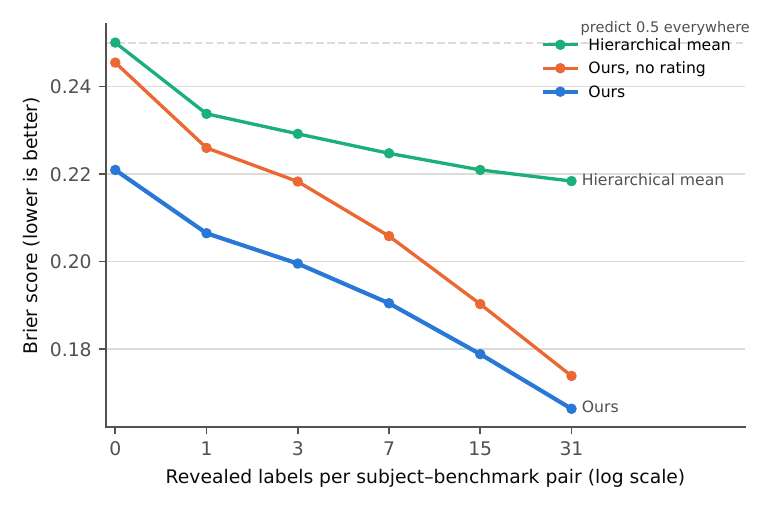}
    \caption{Brier score at each budget on DEV; the ALC in Table~\ref{tab:dev} is the weighted mean of a curve's six points. The rating is the main term that moves budget 0; the gap to the hierarchical mean widens with more outcomes because the shifts also pool other subjects' outcomes on the same item.}
  \label{fig:budget}
\end{figure}

\begin{table}[ht]
  \caption{Brier ALC on DEV (13 held-out benchmarks, 819 subject--benchmark pairs; lower is better).
  Predicting 0.5 everywhere scores 0.250 at every budget.}
  \label{tab:dev}
  \centering
  \begin{tabular}{lccc}
    \toprule
    Predictor & Brier ALC & Brier, budget 0 & Brier, budget 31 \\
    \midrule
    Empirical mean of revealed outcomes   & 0.282 & 0.250 & 0.220 \\
    Shrunk mean                           & 0.237 & 0.250 & 0.219 \\
    Hierarchical mean                     & 0.229 & 0.250 & 0.218 \\
    Shifts only (no prior, no rating)     & 0.212 & 0.250 & 0.172 \\
    Ours without the rating               & 0.210 & 0.245 & 0.174 \\
    Ours (Eq.~\ref{eq:model})             & \textbf{0.194} & \textbf{0.221} & \textbf{0.166} \\
    \bottomrule
  \end{tabular}
\end{table}

Table~\ref{tab:dev} reports Brier ALC on DEV for our model, for our model without the rating, and for four predictors that use only the revealed outcomes: the empirical mean (the subject's own revealed success rate, or 0.5 with no outcomes), the shrunk mean (the same with one success and one failure added), the hierarchical mean, and the three shifts of Section~\ref{sec:corrections} applied to a flat logit of zero, with no prior and no rating. The last isolates what pooling at the item level contributes: it scores 0.212, so of the 0.035 gap between the hierarchical mean and our model, pooling and the rating each account for about 0.016 and the subject prior for the rest. Figure~\ref{fig:budget} plots the Brier score at each budget for our model, our model without the rating, and the hierarchical mean.

Our model is ahead at every budget. At budget 0 the rating does almost all of the work: the prior alone reaches 0.245 and the rating takes it to 0.221. As outcomes arrive, its lead over the hierarchical mean grows rather than shrinks, because $d_{\text{item}}$ draws on other subjects' outcomes on the same item, which the baseline cannot do.

\subsection{Where the gain comes from}

\begin{table}[t]
  \caption{Ablation of the three shifts on DEV. Brier per budget and ALC; lower is better.}
  \label{tab:ablation}
  \centering
  \small
  \begin{tabular}{lccccccc}
    \toprule
    Variant & ALC & B0 & B1 & B3 & B7 & B15 & B31 \\
    \midrule
    Ours                            & \textbf{0.194} & 0.221 & 0.206 & 0.200 & 0.190 & 0.179 & 0.166 \\
    without $d_{\text{bench}}$      & 0.197 & 0.221 & 0.215 & 0.205 & 0.193 & 0.180 & 0.167 \\
    without $d_{\text{subject}}$    & 0.200 & 0.221 & 0.208 & 0.204 & 0.198 & 0.190 & 0.181 \\
    without $d_{\text{item}}$       & 0.204 & 0.221 & 0.208 & 0.205 & 0.202 & 0.198 & 0.195 \\
    without any shift               & 0.221 & 0.221 & 0.221 & 0.221 & 0.221 & 0.221 & 0.221 \\
    \bottomrule
  \end{tabular}
\end{table}

\begin{figure}[t]
  \centering
  \includegraphics[width=\linewidth]{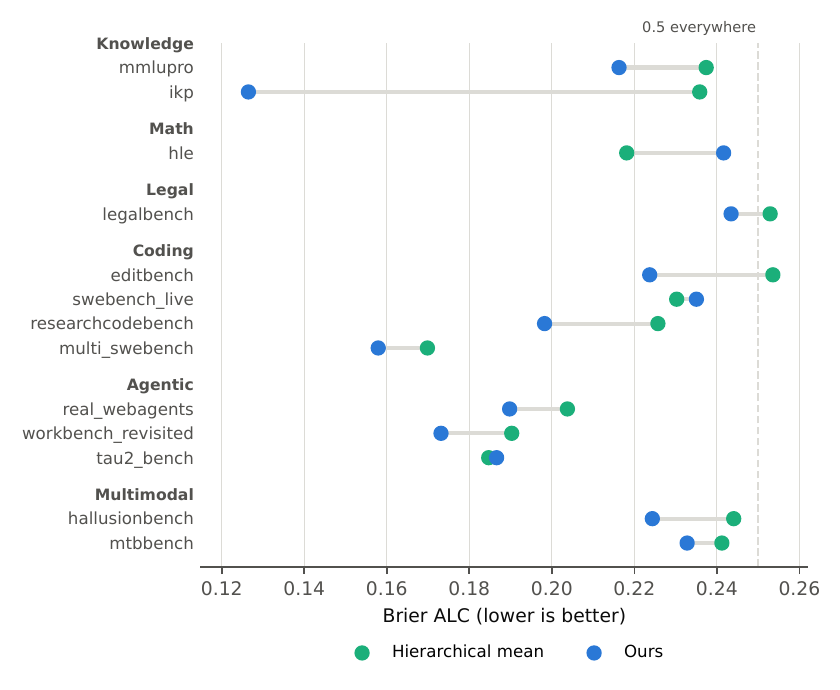}
  \caption{Brier ALC per DEV benchmark, ours against the hierarchical mean, grouped by the domain the rater
  assigns to most of the benchmark's items.}
  \label{fig:perbench}
\end{figure}

Table~\ref{tab:ablation} removes one shift at a time. Without any shift the model is prior plus the rating and scores 0.221 at every budget. $d_{\text{bench}}$ does most of its work at the first outcome: removing it leaves budget 1 at 0.215 instead of 0.206. $d_{\text{subject}}$ matters from budget 3 on. $d_{\text{item}}$ is the largest single contributor to the ALC and most of the improvement beyond budget 15, because on DEV each benchmark has many evaluated subjects whose outcome on a shared item can be pooled. Figure~\ref{fig:perbench} breaks the DEV score down by benchmark: our model beats the hierarchical mean on ten of thirteen, with the largest margins on the knowledge benchmarks where the rating is strongest, and is behind on hle, tau2\_bench, and swebench\_live.

\subsection{How much the rating helps, and where}
\label{sec:rating-results}

We rated the 21,888 distinct items that the DEV protocol uses. We recorded an observed accuracy alongside the rating for 9,320 of them. To check the ratings, we took the 8,866 of these with at least three responses, so that each has a usable observed accuracy, and computed within each benchmark the Spearman correlation between the rating and that accuracy (Table~\ref{tab:rating}). The rating is strongly predictive on the two knowledge benchmarks, weak to moderate on nine of the other eleven ($+0.09$ to $+0.34$), and uninformative on tau2\_bench, an agentic benchmark, and on mtbbench, a multimodal benchmark whose images are not in the data. The domain weights of Section~\ref{sec:rating-method} were set from these correlations at the level of the domain, not the benchmark.

\begin{table}[t]
  \caption{Within-benchmark Spearman correlation between the Haiku rating and observed item accuracy on
  DEV items with at least three responses.}
  \label{tab:rating}
  \centering
  \small
  \begin{tabular}{lrr@{\hskip 2em}lrr}
    \toprule
    Benchmark & $n$ & $\rho$ & Benchmark & $n$ & $\rho$ \\
    \midrule
    ikp & 688 & $+0.91$ & researchcodebench & 207 & $+0.18$ \\
    mmlupro & 3018 & $+0.59$ & multi\_swebench & 741 & $+0.11$ \\
    workbench\_revisited & 263 & $+0.34$ & real\_webagents & 210 & $+0.11$ \\
    editbench & 344 & $+0.28$ & hle & 448 & $+0.09$ \\
    legalbench & 1402 & $+0.23$ & tau2\_bench & 220 & $-0.07$ \\
    swebench\_live & 282 & $+0.19$ & mtbbench & 252 & $-0.09$ \\
    hallusionbench & 791 & $+0.19$ & \multicolumn{3}{l}{average $+0.23$} \\
    \bottomrule
  \end{tabular}
\end{table}

\section{Limitations}
\label{sec:limitations}

\paragraph{Dependence on the number of subjects per benchmark.}
$d_{\text{item}}$ pools other subjects' outcomes on the same item and is the largest contributor to our DEV score, where many subjects share each benchmark. When a benchmark has only one or two scored subjects this term rarely acts, and the rating and the other two shifts carry the method. Our DEV numbers are therefore optimistic for a test set with sparse subject coverage. To measure this, we kept two randomly chosen subjects on each DEV benchmark and removed all others, so that only those two subjects' outcomes are revealed or scored, and averaged over 20 random draws with every benchmark weighted equally. Our model then scores 0.214 against 0.227 for the hierarchical mean and is ahead in 19 of the 20 draws; without $d_{\text{item}}$ it scores 0.215. With all subjects and the same weighting, the scores are 0.204 and 0.222.

\paragraph{The rating is a domain-specific signal.}
Outside the knowledge benchmarks the rating is weak (Table~\ref{tab:rating}), and in the agentic and multimodal domains it receives weight zero, which also discards the moderate signal on workbench\_revisited. The domain weights were set on DEV, whose mix of domains may differ from the test pool's, and the domain label is itself a model output. On tau2\_bench every item is longer than the 3,000 characters the rater reads, and the items share only four distinct openings, so the rater cannot tell them apart.

\paragraph{External dependency at scoring time.}
The rating requires one inference-API call per unseen item. This adds cost, latency, and a dependence on the provider's availability, and the neutral fallback degrades the model silently if calls fail.

\paragraph{Model selection on DEV only.}
The damping factor, the three strengths, and the domain weights were all chosen on the same 13 DEV benchmarks that Tables~\ref{tab:dev} to~\ref{tab:rating} report, so the DEV score is an in-sample estimate for those few settings and the test benchmarks may reward different values. We did not check these settings on benchmarks outside DEV.

\section{Reproducibility and disclosures}
\label{sec:repro}

Code, the trained prior weights, and the cached DEV ratings are released at \url{https://github.com/HettyPatel/NeurIPS-Predictive-AI}. \texttt{download.py} fetches the dataset at commit \texttt{5407445} of \texttt{measurement-db} (7 October 2026), the revision all reported numbers use; \texttt{features.py} builds per-benchmark features; \texttt{evaluate.py} implements the DEV protocol; \texttt{experiments.py} reruns Tables~\ref{tab:dev} and~\ref{tab:ablation} and the two-subject variant of Section~\ref{sec:limitations} (no API calls, since \texttt{data/ratings.jsonl} is committed); \texttt{rate.py} rates items and computes Table~\ref{tab:rating}; \texttt{train\_and\_zip.py} trains on all 160 benchmarks and builds the submitted zip. The committed \texttt{weights.npz} is byte-identical to the submitted one. The released \texttt{model.py} fixes the cache key for the fitted shifts, which in the submitted entry covered only part of the revealed list; on DEV the two versions give identical scores at every budget. Training is not bit-deterministic across machines: a rerun of Tables~\ref{tab:dev} and~\ref{tab:ablation} with the priors retrained on a CPU scored an ALC of 0.1933 against 0.1938, with every per-budget score within 0.002 of the reported one and the ordering of all variants unchanged. The submitted Codabench entry is \textbf{1031289} (team SL18).

The released code contains no API key. The key travels inside the submitted zip as \texttt{submission\_config.json}, which is gitignored in the repository; to rate new items locally, place a key in that file or in the \texttt{ANTHROPIC\_API\_KEY} environment variable, as the README describes. Evaluating on DEV needs no key because the ratings are committed.

\paragraph{Cost.}
Rating is the only paid step. Haiku at low reasoning effort costs about \$0.30 per 1,000 items. A formative run on the platform costs about \$0.15, and rating the 21,888 DEV items once cost about \$6. Ratings are cached by item text, so repeated runs on the same items are free, and a cap of 60{,}000 live calls per process bounds the spend of any single run. 

\paragraph{Pretrained models and training sources.}
\texttt{all-MiniLM-L6-v2} \cite{allminilm} for subject-name embeddings; \texttt{claude-haiku-5-5} (Anthropic API) as item rater, called with plain completions and no tools. Training used the public \texttt{measurement-db} release and nothing else.

\paragraph{LLM-based assistants.}
We used Claude Code as a coding assistant for scripting, and Claude and Grammarly as writing assistants. The authors reviewed all code, results, and text and take full responsibility for the content.

\section*{Acknowledgements}
Research at UCR was supported in part by National Science Foundation CAREER grant no.~IIS~2046086, grant no.~2536298, and grant no.~2524228.


\newpage
\bibliographystyle{plainnat}
\bibliography{references}







\end{document}